\documentclass[conference]{IEEEtran}
\IEEEoverridecommandlockouts %
\usepackage{times}

\usepackage[numbers]{natbib}

\usepackage{multicol}
\usepackage{graphicx}
\usepackage{booktabs}
\usepackage{xcolor}
\usepackage{subcaption}
\usepackage{pgfplots}

\newcommand{\CMcomment}[1]{#1} %
\newcommand{\PBcomment}[1]{#1} %

\pgfplotsset{compat=1.16}
\usetikzlibrary{positioning,calc}
\usepackage[bookmarks=true]{hyperref}
\usepackage{cuted}
\usepackage{capt-of}

\graphicspath{{resources/}}

\hypersetup{
  pdftitle={Fully On-Board: Real-Time Multimodal VLA Navigation on Embedded Hardware},
  pdfauthor={Peter B\"ohm, Saimunur Rahman, Abdelwahed Khamis, Sagun Man Singh Shrestha, Chris McCool, Peyman Moghadam},
  pdfsubject={Edge Deployment of VLA Navigation},
  pdfkeywords={vision-language-action; navigation; edge deployment; TensorRT; quantization}
}

\begin{document}

\title{Fully On-Board: Real-Time Multimodal\\VLA Navigation on Embedded Hardware}

\author{Peter~B\"{o}hm, Saimunur~Rahman, Abdelwahed~Khamis,\\
        Sagun~Man~Singh~Shrestha, Chris~McCool, and~Peyman~Moghadam%
  \thanks{The authors are with CSIRO Robotics, Brisbane, Australia.
          Corresponding author: Peter B\"{o}hm (\texttt{peter.bohm@csiro.au}).}%
}

\maketitle

\begin{strip}
  \centering
  \includegraphics[width=\textwidth]{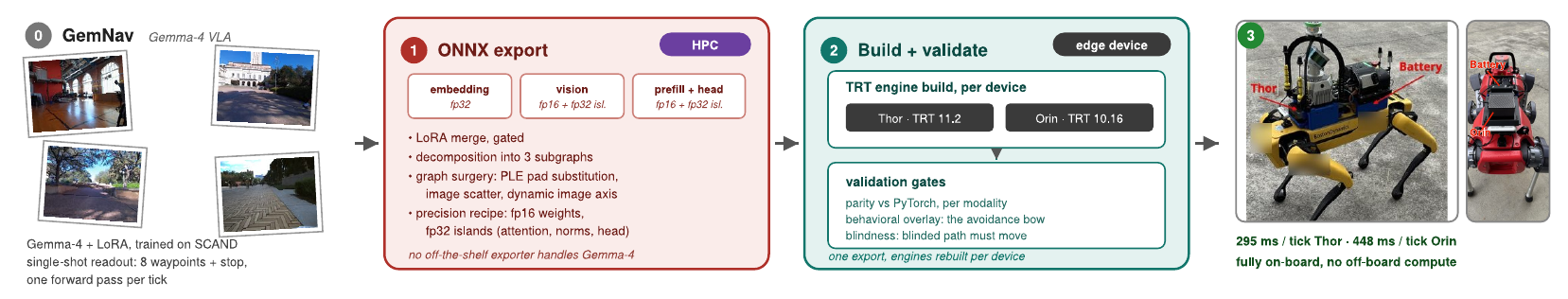}
  \captionof{figure}{Edge deployment of a Gemma-4-based VLA. GemNav, a
  Gemma-4 navigation policy with a single-shot discrete readout, trained
  on SCAND (0), is
  exported to ONNX by graph surgery on the training host (1), then built
  into TensorRT engines and validated on each edge device (2), and
  deployed fully on-board (3).}
  \label{fig:hero}
\end{strip}

\begin{abstract}
Vision-language-action (VLA) models bring foundation-model perception
to robot navigation, but they are commonly evaluated with the model
off-board, while a robot in the field must run its policy on an
embedded computer. We propose a
deployment method that brings GemNav, a Gemma-4-based navigation VLA,
fully on-board NVIDIA Jetson Thor and Orin: a single-forward discrete
readout that removes the autoregressive action-decoding loop, a
strongly-typed TensorRT export with precision assigned per component by
graph surgery, and behavioral validation gates. %
The deployed engines
run one control tick in 261\,ms on Thor and 398\,ms on Orin, track the
PyTorch reference to within centimeters per goal modality, and
reproduce its obstacle-avoidance behavior; with the same checkpoint,
the autoregressive path takes 962\,ms. An empirical study of the
remaining deployment levers finds that on this hardware integer
quantization buys memory at the cost of latency and energy: four-bit
weights cut peak memory by about 30\% but add 42--138\% latency and
lose the image-goal modality. Export failures are silent, and an
engine can build, emit plausible trajectories, and be blind; the
proposed gates catch what offline parity metrics miss.
\end{abstract}

\IEEEpeerreviewmaketitle

\section{Introduction}
\label{sec:introduction}

\CMcomment{
Vision-language-action (VLA) models bring foundation-model perception
to robot navigation. 
To achieve this, they frequently build on top of a pretrained vision-language backbone which inherits open-world visual grounding from internet-scale pretraining~\cite{zitkovich2023rt2, kim2024openvla, black2024pi0}.
This approach has been successfully used to learn policies that can navigate to goals given as images, language, or poses through environments they were never trained in~\cite{cheng2024navila, hirose2025omnivla, gemnav2026}.
A difficulty frequently faced when deploying such models is how to ensure they are executable on robots, which are a resource limited environment.}

\CMcomment{
To date, most such models build on a small set of open vision-language backbones.
Examples of this include Llama-2 through Prismatic in OpenVLA and its navigation descendant OmniVLA~\cite{kim2024openvla, karamcheti2024prismatic, hirose2025omnivla}, PaLI-X in RT-2~\cite{zitkovich2023rt2}, PaliGemma in $\pi_0$~\cite{black2024pi0}, VILA in NaVILA~\cite{cheng2024navila}, and Qwen2.5-VL in JanusVLN~\cite{zeng2026janusvln}; the choice of backbone is itself the subject of recent benchmarking~\cite{zhang2026vlm4vla}.
Gemma-4~\cite{gemma4_2026} is a natural next backbone, with native vision and open weights from 2B to 31B, but no recipe exists for running a Gemma-4-based VLA on an embedded GPU.
\PBcomment{LiteRT-LM, Google's published pathway for quantized on-device Gemma, does not run the model on the Jetson GPU, and its CPU backend falls far short of the required control rate.}
}

\CMcomment{To get on the robot, these models make use of common optimization approaches such as quantization~\cite{zhang2026quantvla, xu2026qvla, zheng2026dyqvla, shin2026smallvlm} and on-device runtimes such as llama.cpp~\cite{williams2026litevla, yang2026jetsonpi}. %
Recent studies have found that one of the dominant costs is to decode the autoregressive action 
which can account for up to 75\% of end-to-end VLA latency~\cite{vishwanathan2026characterizing}. 
One way to solve this is to restore parallel decoding as was the case for manipulation VLAs in~\cite{kim2025oft} and more recently GemNav~\cite{gemnav2026} follows the same
design for navigation, where eight waypoints and a stop class are output during a single forward pass.
Currently, boutique exporters have to be built for each backbone usually to ensure for a specific given input set it provides close to the relevant output.
Missing from this is a structured approach to confirm that not only is the graph correct but also that potential failure points are actively queried.
}

\CMcomment{
To address this we provide a structured approach to optimize and validate a VLA model for the task of robot navigation.
We choose a new backbone, Gemma-4~\cite{gemma4_2026}, for which there exists no current recipe for optimized deployment on embedded systems, and use GemNav~\cite{gemnav2026}, a Gemma-4-based navigation VLA, as the worked example.
To do this, we produce a graph (network) that from a single-forward pass provides a discrete estimate of the actions to perform.
Further, we introduce key validation stages/gates to ensure that the optimized model performs as expected.
This results in a Gemma-4 based navigation model that runs on consumer-level hardware such as a Jetson Thor or Orin at 261\,ms per tick or 398\,ms respectively.
Such a model is not only performant in terms of speed but also maintains precision with regards to reaching the desired location (within centimeters) and retaining its obstacle-avoidance behavior.
In doing so, we make the following contributions:}

\begin{itemize}
  \item an export recipe for the Gemma-4 backbone, which no off-the-shelf
  exporter handles: the embedding lookups, the vision tower, and the
  language model with its readout head are exported separately, each at
  its own precision, and joined at inference time;
  \item a same-checkpoint, same-device measurement of the autoregressive
  decoding cost: a single-forward discrete readout cuts per-tick latency
  on Jetson Thor from 962\,ms to 261\,ms;
  \item a validation methodology of five gates, three numeric (merge,
  decomposition, parity) each paired with a behavioral one (blindness,
  obstacle overlay); the \emph{blindness gate} zeroes the image features
  and requires the trajectory to change, catching an engine that builds,
  drives, and is blind;
  \item an empirical study of the remaining deployment levers on Jetson
  (runtime, precision recipe, integer quantization, vision-feature
  caching, power mode): quantization is a memory lever, not a latency or
  energy lever.
\end{itemize}

\section{Related Work}
\label{sec:related_work}

\emph{The autoregressive bottleneck.} Profiling of VLA policies on
embedded hardware attributes up to 75\% of end-to-end latency to the
memory-bound action-generation phase~\cite{vishwanathan2026characterizing},
and a survey of embodied foundation models at the edge reports
autoregressive policies bandwidth-bound across
platforms~\cite{grover2026edgesurvey}. Systems responses hide this phase
rather than remove it: ActionFlow overlaps the decode of one control step
with the prefill of the next~\cite{dai2025actionflow}, and Jetson-PI runs
the policy asynchronously on Orin, correcting for actions computed on
stale observations~\cite{yang2026jetsonpi}. OpenVLA-OFT showed for
manipulation that the loop can be removed outright, with parallel
decoding improving both throughput and success~\cite{kim2025oft}; GemNav's
readout follows the same design (Section~\ref{sec:system}), and this
paper measures what its removal is worth on the robot's own computer.

\emph{Navigation VLAs on real robots.} NaVILA couples a VLA that emits
mid-level actions in language with a learned locomotion policy on legged
robots~\cite{cheng2024navila}.
AsyncVLA addresses the same constraint we do from the opposite side of
the network link: a 76M-parameter adapter on the robot's Orin executes
trajectories guided by an 8B foundation navigator on a remote
workstation, and tolerates link delays of several
seconds~\cite{hirose2026asyncvla}. In this paper the foundation model
itself runs on the robot; no off-board compute or link tolerance is
required.

\emph{VLA quantization methods.} QuantVLA, QVLA, and DyQ-VLA advance
post-training quantization for manipulation VLAs and evaluate on
LIBERO-family benchmarks~\cite{zhang2026quantvla, xu2026qvla,
zheng2026dyqvla}. Their reported speedups are desktop-GPU results: QVLA
measures on an RTX~4090 and DyQ-VLA serves inference from an A100 with
custom INT4 kernels. On Jetson with deployable kernels we measure the
opposite sign: quantization buys memory but costs latency and accuracy.

\emph{Edge deployment systems.} LiteVLA-Edge is the closest in genre: a
compact VLA quantized to 4~bits and served by llama.cpp on Orin inside a
ROS~2 stack, reported at 150\,ms end-to-end~\cite{williams2026litevla};
its evaluation is timing-only, with no task-performance accounting. A
component-wise study of small-VLM quantization on Jetson reports INT4
slowing token generation through dequantization overhead and
per-component precision sensitivity~\cite{shin2026smallvlm}, consistent
with what we measure at 8B scale. These works deploy compact models;
we deploy the foundation model itself and validate its behavior, not
only its timing.

\section{Preliminaries}
\label{sec:system}

Gemma-4 pairs a vision tower with a decoder-only language model
(Figure~\ref{fig:gemma4}). The vision tower is a SigLIP-style Vision
Transformer (ViT, 16 layers) that encodes each 224$\times$224 image into
512 tokens; its features are scattered into reserved image slots of the
text sequence. The language model runs 35 decoder layers with multi-query
attention (MQA) and dual rotary position embedding (RoPE), followed by the
output head. %

The distinguishing component is the per-layer embedding (PLE) path. Besides
the standard token-embedding table, Gemma-4 carries a second table whose
projected rows are fed into every decoder layer, not only the first. Before
both lookups, image-token positions are substituted with the pad token; the
image content enters through the vision features alone. An export that
omits this substitution feeds wrong PLE rows for every image token into all
35 layers.

GemNav~\cite{gemnav2026} is a navigation policy built on a Gemma-4 backbone, adapted with low-rank adaptation (LoRA) and trained end to
end. %
Because Gemma-4 ships with a vision tower, no encoder is bolted on or
separately engineered, unlike Llama-2-based VLAs. The goal is given per
modality: a goal image, a 2D pose, or both. Architectural and training
details are in~\cite{gemnav2026}.

The action space is discrete: every waypoint coordinate is a class over
value bins rather than a regressed number. The policy emits eight
waypoints and a three-way stop class through this value-bin codec: 64 bins spanning
$\pm$15\,m, a bin width of 0.469\,m, soft-decoded by softmax expectation
over bin centers. This bin width is the unit of every export-fidelity
tolerance in Section~\ref{sec:validation}. GemNav is single-shot: a
readout head predicts the bin logits of all eight waypoints and the stop class from one forward pass; no autoregressive (AR)
decode loop runs. %

Single-pass prediction is the prevalent design wherever real-time control
is the goal. RT-1 predicted binned actions in one forward pass to meet its
control budget~\cite{brohan2022rt1}; ACT predicts chunked actions with a
regression head~\cite{zhao2023act}; compact navigation policies predict
waypoints in a single forward~\cite{shah2022gnm, shah2023vint};
OpenVLA-OFT restored parallel decoding for manipulation
VLAs~\cite{kim2025oft}. Token-by-token action decoding is the exception
that vision-language-model (VLM) interface VLAs introduced, and it is
expensive~\cite{vishwanathan2026characterizing}; this paper therefore
uses the single-forward readout throughout.
\section{Method}
\label{sec:method}
\label{sec:export}

\begin{figure}[t]
  \centering
  \includegraphics[width=0.95\columnwidth]{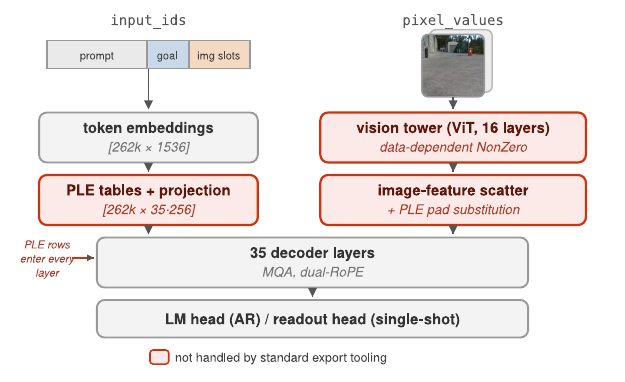}
  \caption{Gemma-4 structure as seen by the exporter. Red blocks are the
  parts standard tooling does not handle: the per-layer-embedding (PLE)
  tables whose rows enter every decoder layer, the pad substitution and
  image-feature scatter between the branches, and the data-dependent
  NonZero in the vision tower. Dimensions shown are for the 2B variant.}
  \label{fig:gemma4}
\end{figure}

\begin{figure}[t]
  \centering
  \includegraphics[width=0.95\columnwidth]{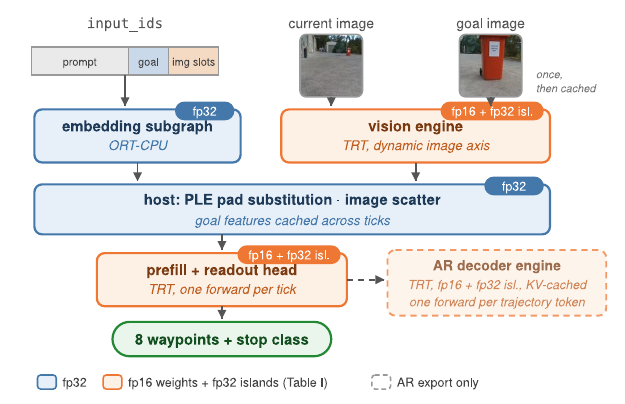}
  \caption{Per-tick inference dataflow of the single-shot export. Color
  encodes precision: blue components run in fp32; orange engines run fp16
  weights with the fp32 islands of Table~\ref{tab:precision}. The dashed
  decoder engine exists only in the AR export used for the ablation.}
  \label{fig:pipeline}
\end{figure}

The proposed method turns the trained GemNav checkpoint into validated
engines on each device (Figure~\ref{fig:hero}): precision is assigned
per component by explicit graph
surgery, the exported components are stitched into the per-tick pipeline
by host-side glue, and every build must pass behavioral gates before it
drives the robot.

Three parts of the Gemma-4 structure are not handled by standard export
tooling,\footnote{By standard tooling we mean the stock export paths for
transformer VLMs: \texttt{torch.onnx.export}, the Hugging Face Optimum
exporter (the basis of the public onnx-community Gemma builds), and
TensorRT's ONNX parser consuming the resulting graph unmodified.}
and they are the highlighted blocks in Figure~\ref{fig:gemma4}: the PLE
lookup with its pad-substitution semantics, the data-dependent
image-feature scatter between the two branches, and a data-dependent
NonZero pattern inside the vision tower. The embedding lookups are further
constrained in practice: as memory-bound gathers over large tables they
gain nothing from the GPU, and the CPU runtime that executes them
provides no fp16 kernels, so this component runs in fp32.

The vendor quantization pathway fails on Jetson. Google's published
route for on-device Gemma is LiteRT-LM, whose bundles ship quantized
weights; on Jetson its GPU backend does not run Gemma-4, and its CPU
backend does not approach the control budget. Neither does any other
off-the-shelf runtime take this model onto the Jetson GPU:
\texttt{onnxruntime-genai} does not support the Gemma-4 structure, and
no CUDA-13 aarch64 build of \texttt{onnxruntime-gpu} exists.

\subsection{Component-wise precision under strong typing}
\label{sec:export:precision}

TensorRT (TRT)~11 is strictly strongly typed: precision is not a builder flag but
a property of the graph itself, so every cast is an explicit graph-surgery
edit. The resulting recipe is therefore stated exactly in the graph;
Table~\ref{tab:precision} lists it per component: weights are fp16 and a
fixed set of operations stays fp32. Table~\ref{tab:tooling} lists the
toolchain and the per-device engine builds.

\begin{table}[t]
  \caption{Precision recipe per exported component. Weights inside the TRT
  engines are fp16; the listed operations remain fp32 through explicit
  graph casts.}
  \label{tab:precision}
  \centering
  \footnotesize
  \setlength{\tabcolsep}{4pt}
  \begin{tabular}{llll}
    \toprule
    Component & Runtime & Weights & fp32 islands \\
    \midrule
    Embedding subgraph & ORT-CPU & fp32 & entire subgraph \\
    Vision engine & TRT & fp16 & attention, norms, NonZero \\
    Prefill + readout head & TRT & fp16 & \parbox[t]{2.6cm}{\raggedright attention, RMSNorm, dual-RoPE, softmax, output head} \\[2.2ex]
    Decoder engine (AR) & TRT & fp16 & as prefill \\
    \bottomrule
  \end{tabular}
\end{table}

\begin{table}[t]
  \caption{Deployment toolchain. Engines are rebuilt per device from the
  same ONNX export. The TRT builder version is part of the recipe: TRT
  10.13 miscompiled this graph (6 of 18 teacher-forced positions matched);
  10.16 and 11.1 compile it correctly.
  }
  \label{tab:tooling}
  \centering
  \footnotesize
  \setlength{\tabcolsep}{4pt}
  \begin{tabular}{lcc}
    \toprule
    & Thor & Orin \\
    \midrule
    Device            & Jetson AGX Thor      & Jetson AGX Orin \\
    GPU architecture  & Blackwell (SM110)    & Ampere (SM87) \\
    JetPack / CUDA    & 7.2 / 13.2           & 7.2 / 13.2 \\
    TensorRT          & 11.1                 & 10.16 \\
    ONNX Runtime      & 1.27                 & 1.27 \\
    Export (PyTorch / ONNX opset) & \multicolumn{2}{c}{2.12.1 / opset 18} \\
    \bottomrule
  \end{tabular}
\end{table}

\subsection{Exported inference components}
\label{sec:export:components}

The single-shot export comprises three components
(Figure~\ref{fig:pipeline}): (i)~the embedding subgraph, (ii)~the vision
engine, and (iii)~the prefill engine with the readout head. No decode loop
is exported. Two glue steps run on the host between the components: the
PLE pad substitution and the scatter of image features into their prompt
slots.

The \emph{embedding subgraph} produces the text embeddings and the projected
PLE rows for all 35 decoder layers from the input ids. It runs in fp32 on
the ONNX Runtime (ORT) CPU backend, where its index-heavy gather
operations are cheap and fp16 kernels do not exist. Its outputs are
assembled with the vision features on the host into the prefill inputs.

The \emph{vision engine} is a TRT engine exported with a dynamic image
axis: one build serves any number of images per tick.
The image count is a symbolic dimension of the exported graph, and the
engine is built with an optimization profile over that dimension, so a
single engine binary executes whatever set of frames a tick supplies.

Vision features are cached per frame. The goal image is encoded once per
run, and each history frame is reused from the tick in which it was the
current frame, so a tick encodes exactly one fresh frame regardless of
history depth; the cache holds one entry per prompt image plus the
incoming frame. Together with the dynamic image axis, this cache is what
makes the history configurations affordable
(Section~\ref{sec:results:latency}).

The \emph{prefill engine}, a second TRT engine, consumes the assembled
sequence and produces the bin logits of all eight waypoints and the stop
class in one forward pass; the readout head is exported as part of this
graph.

The AR export carries the same three subgraphs plus a key-value (KV)
cached decoder engine. The decoder engine performs one forward per emitted token,
extending the caches the prefill engine produced, at roughly 29\,ms per
step on Thor; a trajectory's token sequence therefore costs that many
sequential steps, and this decode phase accounts for the bulk of the AR
tick. %
\subsection{Validating the exported model}
\label{sec:validation}

\begin{figure}[t]
  \centering
  \includegraphics[width=\columnwidth]{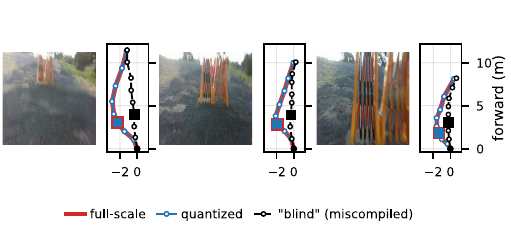}
  \caption{Behavioral overlay on obstacle footage: ego view and predicted
  paths during a barricade approach;
  squares mark the actuated waypoint. Each plot shows three paths from
  identical inputs: full-scale before quantization (red, drawn wide),
  successfully quantized (blue), and the logged path of a quantized export
  with miscompiled vision (black, dashed). The blind export's maximum
  lateral excursion is 1.2\,m versus 2.9\,m full-scale, with the same goal
  endpoint; the quantized engine matches the full-scale path to 0.02\,m.
  }
  \label{fig:overlay}
\end{figure}

The exported engine must reproduce the behavior of the model it was
exported from. We propose five validation gates: (i)~the merge gate,
(ii)~the decomposition gate, (iii)~the blindness gate, (iv)~the parity
gate, and (v)~the behavioral overlay. Offline parity has limited power
against the failures that matter on a robot, so each gate states what it
bounds and what it cannot see, and the numeric gates (i, ii, iv) are
paired with behavioral ones (iii, v).

Tolerances are fractions of the bin width (0.469\,m), the quantization
step of the action codec, and the signal they watch for is systematic
growth along the path. Each gate therefore logs a per-waypoint deviation
profile rather than a scalar.

The \emph{merge gate} compares waypoints before and after the LoRA merge
that precedes export, with a tolerance of 10\% of one bin.
It bounds the merge step only and cannot see anything downstream of it.

The \emph{decomposition gate} compares the decomposed graph pipeline
against the monolithic forward on the same weights. Both sides run in
PyTorch, so the gate checks only the split into components and the host
glue between them; the ONNX graphs and the engines are never exercised.

The \emph{blindness gate} zeroes the image features and requires the
trajectory to move. Most navigation data is straight walks,
so a pipeline whose vision features never reach the readout still emits
plausible straight trajectories and passes every parity check; this gate
is the one that catches the miscompiled-vision failure described in
Section~\ref{sec:discussion}.

The \emph{parity gate} compares the engine against native PyTorch
execution (eager mode) per modality:
stop-class agreement, average displacement error (ADE), maximum waypoint
delta, and bin-logit cosine, on a validation set selected by detour rather
than by index, since the straight-walk majority is where every method
looks correct. All waypoints are evaluated,
and metrics are reported per modality.

The \emph{behavioral overlay} runs the engine on obstacle footage and
overlays the interior path against PyTorch: the engine must reproduce the
avoidance bow, not only the endpoint (Figure~\ref{fig:overlay}).
Agreement of the bow across devices built from the same export (two CUDA
architectures, two TRT major versions) is strong evidence of export
fidelity.
\section{Experimental Setup}
\label{sec:setup}
\label{sec:experiments}

All experiments run on two embedded devices with an identical software
line. Jetson AGX Thor and Jetson AGX Orin both run JetPack~7.2 and
CUDA~13.2 (Table~\ref{tab:tooling}); engines are rebuilt per device from
the same ONNX export. Thor operates at the 120\,W power mode and Orin at
MAXN.

Every single-shot number
uses the same E2B checkpoint; the AR ablation uses an AR-trained
checkpoint of the same architecture, as the single-shot checkpoint
cannot run the AR path.

Offline evaluation uses one in-distribution and one out-of-distribution
set. SCAND is the training distribution; TokenWalker v1p0 is
out-of-distribution; data and splits follow the GemNav
paper~\cite{gemnav2026}.
Validation samples are selected by detour rather than by index.
Metrics are reported per goal modality, never combined. ADE is the
headline metric; FDE is reported only for image-only goals, since a pose
goal fixes the predicted endpoint by
construction.\footnote{With a 2D pose goal the network places the final
waypoint on the given goal coordinates, so FDE measures goal
reproduction rather than navigation quality. Empirically, pose-goal FDE
is $\approx$0.19\,m, at the level of the bin discretization, in every
configuration of Table~\ref{tab:quantsens}, including those whose
interior paths degrade severely.}

Latency is reported as warm mean with p95 over a stated number of ticks, under the
deployment profile: one fresh camera frame per tick, goal features
cached. History configurations H$n$ add $n$ past frames to the current
one. The compared backends are native PyTorch and the TRT engines;
\texttt{torch.compile} is not a viable third backend: compilation
completes, but the compiled single-shot forward fails at execution with
a device-side assert on both devices (torch~2.12.1),
while the AR forward compiles and runs.

Closed-loop evaluation uses three course tiers of increasing difficulty
on a Boston Dynamics Spot with the compute payload on-board:
(i)~image-goal navigation, (ii)~obstacle avoidance, and
(iii)~longer-horizon navigation (a 30\,m industrial-yard course).
Each course is run five times per backend with fixed start and goal
across backends.
A run succeeds if the policy stops within
X\,m of the goal;
runs terminate on timeout, on a collision, or when the robot is stuck,
and all three count as failures; collisions are not reported separately. The
robot moves at up to 1\,m/s, so a one-second tick corresponds to up to
a meter of travel between decisions; the 1\,s reference line in the
latency figures marks this operating point.
Metrics: moving time, distance traveled, stop distance, closest
approach to the scoring goal, and SPL on the long-horizon tier.
\section{Results}
\label{sec:results}

\subsection{Accuracy relative to the full-scale model}
\label{sec:results:accuracy}

\begin{figure}[t]
  \centering
  \includegraphics[width=\columnwidth]{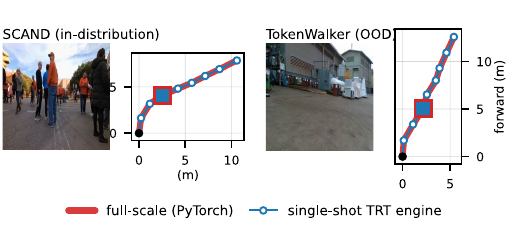}
  \caption{Predicted paths of the full-scale model (red, drawn wide) and
  the single-shot TRT engine (blue) on an in-distribution SCAND
  validation sample (top) and an out-of-distribution TokenWalker sample
  (bottom); squares mark the actuated waypoint. The engine tracks the
  full-scale model to within 0.016\,m on both.
  }
  \label{fig:fidelity}
\end{figure}

The export cost is small against the action discretization. On 15
held-out validation samples spanning all goal modalities
(Table~\ref{tab:fidelity}), the engine matches PyTorch's stop decision
on every sample on both devices, deviates by 0.007--0.008\,m ADE, about
1.5\% of one 0.469\,m bin, and moves no waypoint by more than
0.17\,bins; sub-bin deviations are meaningful because waypoints are
soft-decoded expectations over bin centers, not bin centers themselves
(Section~\ref{sec:system}). On the two representative samples of
Figure~\ref{fig:fidelity} (one in-distribution, one out-of-distribution),
the engine tracks PyTorch to within 0.016\,m.

\begin{table}[t]
  \caption{Export fidelity: single-shot TRT engine against PyTorch, same
  checkpoint, 15 validation samples.}
  \label{tab:fidelity}
  \centering
  \begin{tabular}{lcc}
    \toprule
    & Thor & Orin \\
    \midrule
    Stop-class agreement      & 15/15  & 15/15 \\
    ADE vs PyTorch (m)          & 0.007  & 0.008 \\
    Max waypoint delta (bins) & 0.166  & 0.142 \\
    Bin-logit cosine          & 1.0000 & 1.0000 \\
    \bottomrule
  \end{tabular}
\end{table}

\emph{Obstacle avoidance.} Obstacle avoidance requires special attention: with a 2D pose goal,
a policy can emit plausible
trajectories with near-perfect endpoint error and small aggregate ADE
while driving straight through an obstacle
(Section~\ref{sec:validation}).

On obstacle footage the engine reproduces the avoidance behavior of the
full-scale model. Across three frames of the barricade approach the
engine's maximum lateral excursion matches PyTorch to within 0.02\,m
(2.92, 2.11, 1.60\,m against 2.90, 2.09, 1.58\,m), where the miscompiled-ViT
export of Figure~\ref{fig:overlay} bows at most 1.17\,m and drives through
the barricade.

\subsection{Latency}
\label{sec:results:latency}

\begin{figure}[t]
  \centering
  \includegraphics[width=\columnwidth]{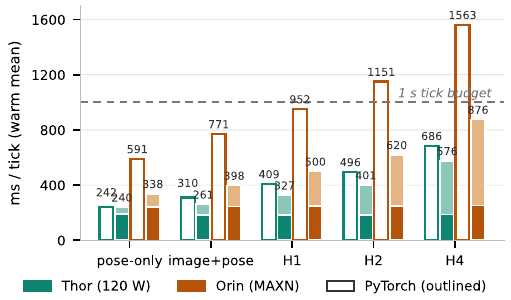}
  \caption{Per-tick latency of the single-shot TRT engine by goal
  modality and history length. %
  Darker segments: vision stage; lighter: prefill + readout. p95 is
  within 4\% of the mean.
  }
  \label{fig:latencymod}
\end{figure}

Latency is stable under sustained load. Over 499 consecutive deployment
ticks on each device (first tick excluded), the standard deviation
stays below 1.2\% of the mean, p99 is within 3\% of the mean, and the
mean does not drift upward over the run, so neither device throttles at
its reported power mode. The cold first tick, including engine load, is
1011\,ms on Thor and 2161\,ms on Orin. Replayed on logged robot footage
rather than the synthetic benchmark inputs, the warm tick is 295\,ms on
Thor and 448\,ms on Orin, 13\% over the benchmark on both devices;
these are the per-tick times of the closed-loop sessions
(Section~\ref{sec:robot}) and of Figure~\ref{fig:hero}.

Latency scales with prompt length
(Figure~\ref{fig:latencymod}).
The measured prompt lengths are 347 tokens for a pose-only goal,
608 for image+pose, and 884, 1142, and 1658 for H1, H2, and H4.

The vision stage is nearly flat across
configurations because history adds no new encoding work: each past
frame was encoded when it was the current frame and its features are
reused from the vision cache of Section~\ref{sec:export:components}, so
every tick encodes exactly one fresh frame regardless of history
depth.

The history cost therefore lands entirely
in the prefill, whose sequence grows with every added frame; the prefill
stage overtakes the vision stage at H1 on Orin and between H2 and H4 on
Thor. The TRT advantage is roughly constant along the history axis,
about 1.2$\times$ on Thor and 1.9$\times$ on Orin.

\subsection{Memory}
\label{sec:results:memory}

For provisioning, an E2B deployment runs in 5.0\,GiB of device memory
on Thor and 10.1\,GiB on Orin with the TRT engines, against 10.6 and
20.2\,GiB for the PyTorch process: the export roughly halves the
memory footprint. Both are load-transient peaks; at steady state TRT
holds 1.7\,GiB on Thor and 7.6\,GiB on Orin, PyTorch about 10\,GiB.

Quantization's memory trade is analyzed with the other quantization
effects in Section~\ref{sec:results:ablation}.

\subsection{Power and utilization}
\label{sec:results:power}

Table~\ref{tab:power} reports sustained power during inference.
Neither device shows throttling
or upward latency drift over the capture. The
two devices spend the same energy per inference, 19.3 against
19.0\,J; Thor simply spends it $1.5\times$ faster. On Orin, MAXN
against the 50\,W mode buys 30\% lower latency for about 8\% more
energy per inference.

\begin{table}[t]
  \caption{Sustained power and energy during TRT inference. Power is the sum of the GPU, CPU, and 5\,V
  system rails; energy is per inference
  at the measured tick time. Thor's tegrastats build reports no
  GPU-utilization line.}
  \label{tab:power}
  \centering
  \footnotesize
  \setlength{\tabcolsep}{4pt}
  \begin{tabular}{lccc}
    \toprule
    & Thor (120\,W) & Orin (MAXN) & Orin (50\,W) \\
    \midrule
    ms / tick             & 263  & 397  & 565 \\
    Sustained power (W)   & 73.5 & 47.7 & 31.0 \\
    Idle power (W)        & 13.7 & 7.5  & 7.4 \\
    GPU utilization       & --   & 83\% & 94\% \\
    Hottest sensor (\,$^{\circ}$C) & 63.2 & 65.1 & 55.0 \\
    Energy / inference (J) & 19.3 & 19.0 & 17.5 \\
    \bottomrule
  \end{tabular}
\end{table}

\subsection{Closed-loop robot evaluation}
\label{sec:robot}

\begin{figure}[t]
  \centering
  \includegraphics[width=\columnwidth]{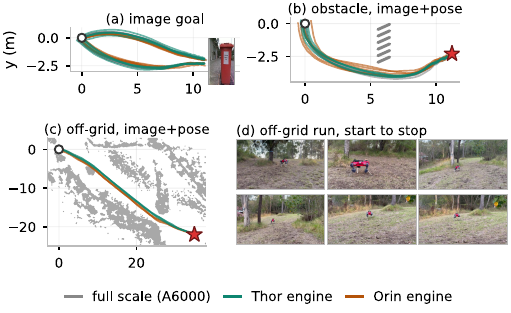}
  \caption{Closed-loop runs on Spot, individual trials: (a)~image-goal
  navigation from two start headings (inset: the goal object),
  (b)~the obstacle course (hatched: obstacle line, position
  approximate), (c)~the 41\,m off-grid course (gray: LiDAR footprint
  of the vegetation either side of the track), and (d)~frames of one
  off-grid run on the ANYmal, start to stop. Star: commanded 2D goal;
  circle: start. The full-scale reference runs on an off-board A6000
  and is therefore absent in~(c).
  }
  \label{fig:closedloop}
\end{figure}

Figure~\ref{fig:closedloop} shows the closed-loop sessions on a Spot
quadruped with the compute payload on-board: image-goal navigation from
two start headings, an obstacle course under an image$+$pose goal, and
a 41\,m course at an off-grid site with no network coverage and no
mains power. On the two car-park courses every run of every backend
reached its goal (five runs per backend and course); per-run moving
time agrees between the engines and the full-scale reference within
about one second on a $\approx$21\,s course, and both engines
reproduce the avoidance bow around the obstacle. The outcome is not
specific to the reported power modes: car-park sweeps on an ANYmal
quadruped at Thor 70\,W, Thor MAXN, and Orin 50\,W also completed
every run.
On the off-grid
course both engines completed three of three runs, stopping within
0.6\,m of the commanded goal after $\approx$42\,m traveled; the
full-scale reference is absent there because no off-board compute was
available, which is the deployment case this paper targets. The same
course was repeated on an ANYmal quadruped with one failure in six
runs across both engines.

\subsection{Ablations}
\label{sec:results:ablation}

We isolate three factors: integer quantization, the decoding
architecture, and the individual deployment levers.

\emph{Integer quantization.} The deployed engine already runs 16-bit
weights, so the ladder continues to int8 and int4.
Four-bit weights cut peak-allocated process memory by about 30\%
(10.0 to 6.9--7.7\,GiB), far from the $4\times$ of the weights alone,
since activations and unquantized components dominate, but they add
42--138\% latency and 38--149\% energy per inference: the
dequantization overhead slows the tick at similar power draw. 8-bit
lowers Thor's draw but runs 2.2$\times$ slower, for 31\% more energy,
and fails outright on Orin (a \texttt{cublasLt} error in the vision
tower's int8 matmul).

\begin{figure}[t]
  \centering
  \includegraphics[width=\columnwidth]{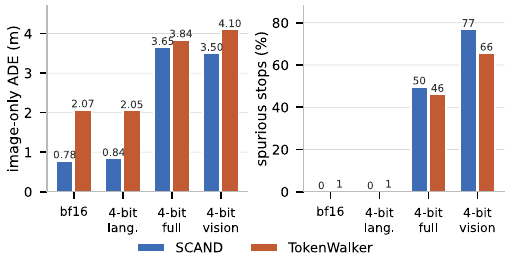}
  \caption{Per-component 4-bit sensitivity on the image-only modality:
  ADE (left) and spurious-stop rate (right) per configuration, on SCAND
  (in-distribution) and TokenWalker (OOD). Quantizing only the language
  backbone matches bf16; quantizing only the vision tower reproduces the
  full-model collapse on both datasets.
  }
  \label{fig:quantsensfig}
\end{figure}

Worse, 4-bit quantization breaks the policy on the image-only modality,
and the damage is concentrated in the vision tower
(Table~\ref{tab:quantsens}, Figure~\ref{fig:quantsensfig}).
Quantizing only the language backbone is nearly free (image-only ADE
0.78 to 0.84\,m against the bf16 reference), while quantizing only the
vision tower reproduces and exceeds the full-model collapse
(3.50\,m, spurious stops on 113 of 147 samples), and the ordering
replicates out of distribution and at the 8-bit rung. This inverts the manipulation-VLA
pattern of fragile action heads and robust vision
encoders~\cite{xu2026qvla, zhang2026quantvla} and is consistent with
the fp32 vision islands of the precision recipe
(Table~\ref{tab:precision}); the readout head is attached in full
precision and is never quantized, so the action-head axis is not
testable here.

The collapse is behavioral, not a metric shift. A spurious stop ends a
navigation run: under 4-bit vision quantization, 77\% of
in-distribution image-goal samples and 66\% out-of-distribution halt
this way, against zero and one sample at bf16, and the trajectories
that survive are more than four times less accurate. Missed stops are
identical across all configurations on both datasets, so the damage
expresses as spurious, vision-driven stops; per-modality reporting
exposes it: a combined ADE reads 1.18 against 1.00 and hides the
collapse.

What matters is what is quantized, not how many bits: LLM.int8 quantizes
activations as well as weights, with an outlier scheme tuned for
language-model activations, while nf4 is weights-only, and the vision
tower's activation statistics take the int8 activation path badly.
Int8 is therefore dominated on every measured axis, slowest, 4-bit's
energy, worst accuracy, and the fp16 engine is not merely the fastest
rung but the only one that preserves the image-goal modality.

\begin{figure}[t]
  \centering
  \includegraphics[width=\columnwidth]{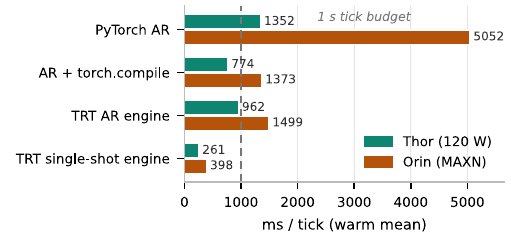}
  \caption{AR decoding ablation: per-tick latency of every AR execution
  path against the single-shot TRT engine (warm means). AR rows use an
  AR-trained checkpoint (the single-shot checkpoint has no AR path) and
  an image-only goal; the Orin TRT AR engine is latency-only and
  parity-unverified; \texttt{torch.compile} rows use cached inputs,
  which favors them. Every AR path on Orin exceeds one second per tick.
  }
  \label{fig:arablation}
\end{figure}

\emph{AR decoding.} The latency gain comes from the readout
architecture, not from a compiler or runtime choice. On the AR path,
\texttt{torch.compile} outperforms the TRT engine on both devices (774
against 962\,ms on Thor, 1373 against 1499\,ms on Orin;
Figure~\ref{fig:arablation}), so the choice of runtime does not close
the gap: the best AR path on either device remains more than $3\times$
slower than the single-shot TRT engine, even with the compiled path
measured on cached inputs and the single-shot engine on the deployment
profile. The single-shot forward itself is the configuration
\texttt{torch.compile} cannot run, so the single-shot readout combined
with the TRT export is the only path that reaches these tick times.

\emph{Deployment levers.} Table~\ref{tab:levers} isolates the
contribution of each deployment choice. Three levers buy latency at no
measured fidelity cost: the single-shot readout (i; $-$73\% on both
devices against the AR engine), the TRT export (ii; $-$16\% on Thor and
$-$48\% on Orin against PyTorch, at an ADE of at most 0.008\,m), and
Orin's MAXN power mode (vi; $-$30\% against the 50\,W mode, for 8\%
more energy per inference).

The precision recipe (iii) is the difference between a working and a
broken export: with it the engine tracks PyTorch to within 0.008\,m
(Table~\ref{tab:fidelity}); with blanket bf16 casting the exported
model is broken. The dynamic image axis (iv) buys one engine for every
tick shape at a fidelity cost of 0.14\,bins.
latency.

\begin{table}[t]
  \caption{Per-component quantization sensitivity: ADE (m) per goal modality on
  500 validation records per dataset, spurious stops on the image-only
  modality, and image-only FDE (m).
  $^\dagger$Collapsed on the
  image-goal modality: the policy stops spuriously on 41--77\% of
  samples; ADE/FDE are computed on the surviving samples only.}
  \label{tab:quantsens}
  \centering
  \footnotesize
  \setlength{\tabcolsep}{3pt}
  \begin{tabular}{llccccc}
    \toprule
    Dataset & Config & pose & img+pose & img-only & Spur. & FDE \\
    \midrule
    SCAND        & bf16 (reference)    & 0.37 & 0.32 & 0.78 & 0   & 1.14 \\
    (in-dist.)   & 4-bit language only & 0.37 & 0.32 & 0.84 & 0   & 1.27 \\
    \cmidrule(lr){2-7}
                 & 8-bit full model$^\dagger$ & 0.90 & 0.96 & \emph{4.11} & \emph{105} & \emph{7.43} \\
                 & 4-bit full model$^\dagger$ & 0.58 & 0.57 & \emph{3.65} & \emph{73} & \emph{6.60} \\
                 & 4-bit vision only$^\dagger$ & 0.65 & 0.79 & \emph{3.50} & \emph{113} & \emph{6.36} \\
    \midrule
    TokenWalker  & bf16 (reference)    & 0.70 & 0.71 & 2.07 & 1   & 3.61 \\
    (OOD)        & 4-bit language only & 0.71 & 0.72 & 2.05 & 1   & 3.62 \\
    \cmidrule(lr){2-7}
                 & 8-bit full model$^\dagger$ & 1.18 & 1.24 & \emph{4.05} & \emph{52} & \emph{7.42} \\
                 & 4-bit full model$^\dagger$ & 0.85 & 0.86 & \emph{3.84} & \emph{59} & \emph{6.76} \\
                 & 4-bit vision only$^\dagger$ & 0.97 & 0.98 & \emph{4.10} & \emph{84} & \emph{7.09} \\
    \bottomrule
  \end{tabular}
\end{table}

\begin{table}[t]
  \caption{Isolated contribution of each deployment lever. Latency
  deltas are Thor\,/\,Orin under the deployment profile at the
  performance power modes; fidelity effects are relative to the
  unmodified path.}
  \label{tab:levers}
  \centering
  \footnotesize
  \setlength{\tabcolsep}{3pt}
  \begin{tabular}{r@{\hspace{4pt}}lcc}
    \toprule
     & Lever & $\Delta$ latency & Fidelity effect \\
    \midrule
    i & Single-shot vs AR decoding & $-$73\% / $-$73\% & \emph{no effect} \\ %
    ii & TRT engine vs PyTorch      & $-$16\% / $-$48\% & ADE $\le$ 0.008\,m \\ %
    iii & fp32 islands vs blanket bf16 & \emph{not meaningful} & working vs broken \\ %
    iv & Dynamic image axis         & \emph{not measured} & 0.055 $\to$ 0.142 bins \\ %
    v & Vision-feature caching     & \emph{not measured} & \emph{no effect} \\ %
    vi & Orin MAXN vs 50\,W mode    & -- / $-$30\% & \emph{no effect} \\ %
    vii & 4-bit quantization         & +42\% / +138\% & img ADE 0.78 $\to$ 3.65\,m \\ %
    \bottomrule
  \end{tabular}
\end{table}
\section{Discussion}
\label{sec:discussion}

Engine behavior is sensitive to the TensorRT version. Rebuilding the AR
engines with an identical recipe after Thor's upgrade from TRT~11.1 to
11.2.1 increased per-tick latency from 794\,ms to 962\,ms, and the 11.1
engines no longer load, as engines are version-locked. TRT~10.13
miscompiled the same graph that 10.16, 11.1, and 11.2 compile correctly
(Section~\ref{sec:export:precision}): the engine built, ran without
error, and produced garbage trajectories. Both change across versions,
silently, so every reported number carries its builder version.

What generalizes is the shape of the recipe rather than its versions.
Across every working build, the operations that required fp32 islands
are those that normalize or reduce over long sequences and those that
produce the output distribution: attention, the normalization layers,
and the readout head; weights tolerated fp16 throughout. The silent
miscompiles we traced sat in data-dependent integer operations. As
a heuristic for other VLA backbones:
sequence-wide reductions and the output head in full precision, treat
every data-dependent integer operation as a validation target, and
accept a build on behavioral evidence, never on build success.

The blindness of the failure reference had the same silent character,
with precision in place of version. Casting the vision tower to blanket
fp16 made TensorRT miscompile the patch-selection \texttt{NonZero} into
an empty selection: the export built, the engine emitted plausible
trajectories, and every image embedding was zero. The same graph runs
sighted under ONNX Runtime and with fp32 attention and selection;
nothing at build time distinguishes the three. This
export is not a constructed baseline: it drove the robot through the
obstacle course (Figure~\ref{fig:overlay}) and is the failure that
motivated the blindness gate.

\section{Conclusion}
\label{sec:conclusion}

We deployed a multimodal foundation-model navigator fully on-board. The
proposed single-forward discrete readout and strongly-typed TensorRT
export brought GemNav to 261\,ms per tick on Jetson Thor and 398\,ms on
Orin; every autoregressive path remained more than $3\times$ slower.
The deployment path, not the model, proved to be where navigation
breaks. Integer quantization saved memory but cost latency, energy, and
the image-goal modality, and the toolchain failures were silent: a
built engine could run without error and still be blind or wrong. The
behavioral validation gates caught every such failure.

\bibliographystyle{plainnat}
\bibliography{references}

\end{document}